\documentclass[letterpaper]{article} 
\usepackage{aaai2027}  
\usepackage[hyphens]{url}  
\usepackage{graphicx} 
\usepackage{natbib}  
\usepackage{caption} 
\usepackage{algorithm}
\usepackage{algorithmic}
\usepackage[table]{xcolor}
\usepackage{newfloat}
\usepackage{listings}
\DeclareCaptionStyle{ruled}{labelfont=normalfont,labelsep=colon,strut=off} 
\floatstyle{ruled}
\newfloat{listing}{tb}{lst}{}
\floatname{listing}{Listing}

\usepackage{booktabs}
\usepackage{multirow}
\usepackage{siunitx}
\usepackage{pifont}
\usepackage{amsmath}

\title{AIX: Accessibility Tree-Based User Intent Extraction from Mobile UI Trajectories}
\author{
    Xiao Zheng\equalcontrib, 
    Zhanye Zhang\equalcontrib, 
    Jiao Zhang, 
    Zheyuan Tian, 
    Meiqi Fang,\\
    Xiaodong Wang, 
    Jin Xia, 
    Jinlong Li\corresponding, 
    Jiaming Xu
}
\affiliations{
    Xiaomi Corporation\\
    zhengxiao3@xiaomi.com
}

\begin{document}
\maketitle
\begin{abstract}
Understanding user intent from UI interaction trajectories is essential for proactive and personalized human--AI interaction on mobile devices. Existing approaches typically rely on screenshot sequences processed by multimodal large language models, incurring substantial computational cost and latency that hinder continuous on-device deployment. In this work, we propose AIX (\textbf{A}ccessibility tree-based user \textbf{I}ntent e\textbf{X}traction), a lightweight two-stage framework that provides an efficient alternative to screenshot-based visual inference. AIX first introduces a semantic region-enhanced action representation that leverages semantic regions constructed from accessibility trees (A11y trees) to transform low-level user operations into a context-rich structured semantic action sequence. It then trains a lightweight language model through fact-aware intent abstraction learning to map the resulting action sequence to a high-level intent while preserving task-critical facts. We further introduce MobileIntent-16K, a benchmark dataset containing 16,388 mobile UI interaction trajectories across 81 scenarios and 205 apps, with temporally aligned A11y trees, screenshots, videos, and low-level user operations. Experiments show that AIX achieves intent extraction performance comparable to screenshot-based approaches. In particular, AIX with MiMo-V2-3B attains \textbf{99\%} of the Micro Bi-Fact F1 achieved by screenshot-based GPT-5 while using only \textbf{2.7\%} of its input tokens, enabling accurate and efficient on-device intent extraction.
\end{abstract}

\section{Introduction}
\label{sec:introduction}
Mobile devices have become a primary interface through which users access digital services and interact with AI-powered applications. Users perform a wide range of daily tasks, such as shopping, communication, navigation, and learning, through sequences of interactions with user interfaces (UIs). These UI interaction trajectories provide rich contextual information about users' ongoing activities and goals. Extracting user intent from these trajectories is therefore important for context-aware human--AI interaction, enabling proactive assistance, personalized recommendation, and long-term user memory modeling~\cite{berkovitch2025identifying, chai2026pira, lyu2026personalalign,wang2026me}.

Existing approaches typically infer user intent from sequences of screenshots~\cite{berkovitch2025identifying, cohen2025small} or videos~\cite{fu2025ui, yang2025fc} using multimodal large language models (MLLMs). In continuous mobile scenarios, such screenshot-based pipelines require repeated screen capture and visual inference at every interaction step, resulting in substantial computational overhead and latency. Moreover, transmitting screenshots or videos to cloud-based models may expose sensitive on-screen information, highlighting the need for lightweight and privacy-preserving on-device intent understanding~\cite{xu2024device}. 

Accessibility Trees (A11y trees)~\cite{takeshita2026a11y} provide lightweight structured representations of UI states, including element text, spatial bounds, and hierarchical relationships. Prior GUI-agent studies have shown that similar structured UI representations can be serialized into HTML-like formats and processed by large language models for mobile task automation~\cite{wen2024autodroid,lee2024mobilegpt,wen2025autodroid}. This raises a central research question:
\textit{can structured signals derived from A11y trees support accurate and efficient on-device intent extraction without relying on screenshot-based visual inference?}

\begin{figure}[t]
 \vspace{-0.3cm}
  \centering
  \includegraphics[width=\columnwidth]{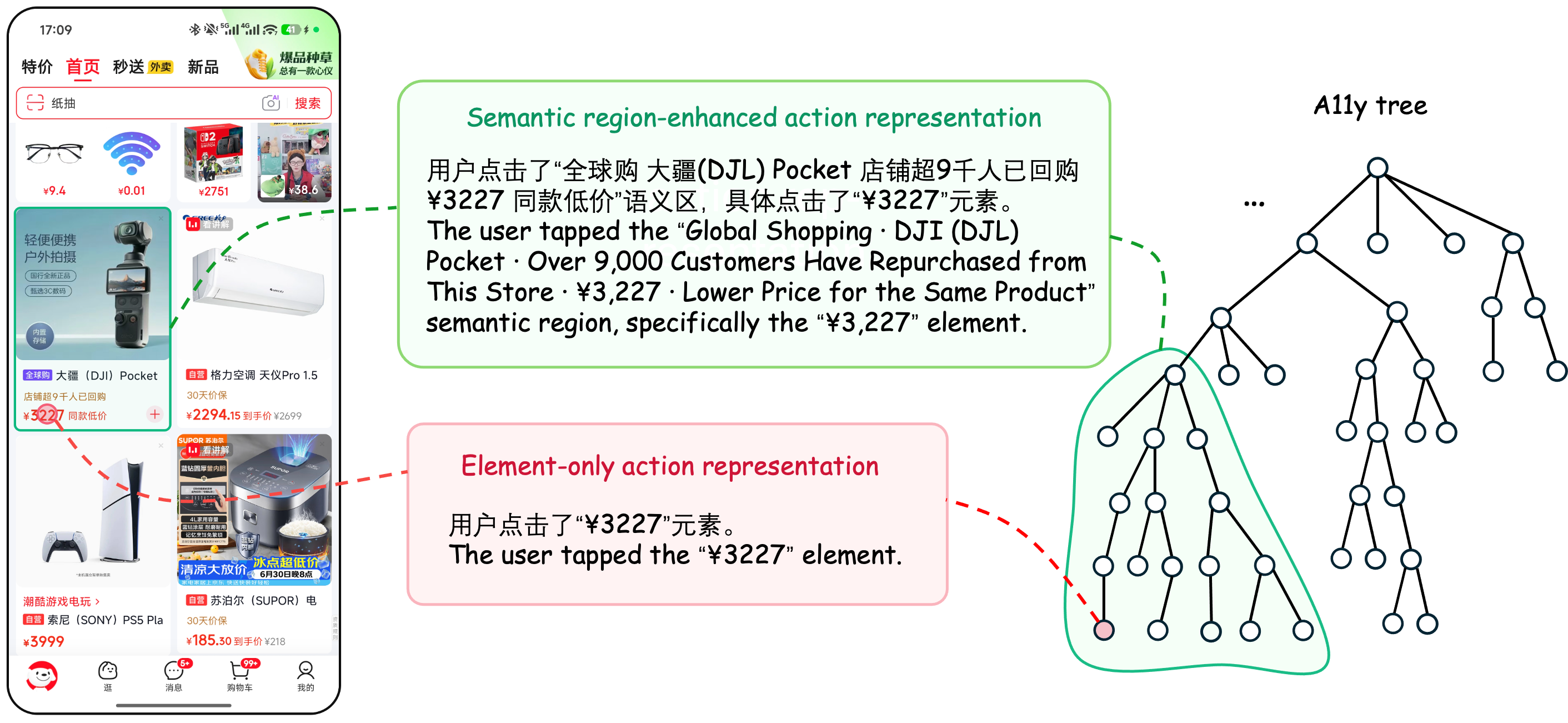}
  \caption{Illustration of element-only and semantic region-enhanced action
  representations. A semantic region is constructed as a connected local subtree of an A11y tree to represent a coherent interaction context.}
  \label{fig:semantic-region-motivation}
  \vspace{-0.3cm}
\end{figure}

In this work, we answer this question by proposing AIX, a lightweight two-stage framework for mobile intent extraction. The first stage derives step-level semantic actions from A11y trees and low-level user operations. A straightforward approach is to represent each operation using the textual content of the A11y tree element at its recorded interaction position. However, an isolated element often provides only fragmented information. As illustrated in Figure~\ref{fig:semantic-region-motivation}, the tapped element ``¥3227'' indicates only a price, whereas its surrounding region reveals the product and purchasing context needed to interpret the operation. To bridge this contextual gap, AIX introduces a semantic region-enhanced action representation. Each semantic region is a connected local subtree of an A11y tree whose
elements collectively convey a coherent interaction context. AIX then leverages these semantic regions in an operation-specific manner to produce context-rich structured semantic actions without requiring pixel-level visual inference. To support efficient on-device intent extraction, the second stage of AIX employs a lightweight language model (e.g., Qwen3-1.7B~\cite{yang2025qwen3} and MiMo-V2-3B~\cite{xiao2026mimo})  to infer a trajectory-level intent while preserving task-critical facts distributed across the structured action
sequence.  Specifically, AIX introduces fact-aware intent abstraction learning: action-grounded intent supervision first establishes the basic mapping from structured action sequences to intents, while Bi-Fact-guided policy optimization further improves factual precision and coverage beyond token-level supervision.

To enable systematic evaluation and facilitate future research, we introduce MobileIntent-16K, a large-scale benchmark dataset that provides
temporally aligned A11y trees, screenshots, videos, and low-level user
operations, together with trajectory-level intent annotations. MobileIntent-16K contains 16,388 mobile interaction trajectories covering 81 scenarios across 205 apps. Experiments on MobileIntent-16K demonstrate that A11y trees support intent extraction performance comparable to screenshot-based approaches across multiple models. Ablation studies validate the effectiveness of the proposed semantic region-enhanced action representation and fact-aware intent abstraction learning. Compared with screenshot-based GPT-5, AIX with MiMo-V2-3B achieves 99\% of its Micro Bi-Fact F1 while using only 2.7\% as many input tokens, highlighting a favorable accuracy--efficiency trade-off for on-device intent extraction. Our contributions are summarized as follows:
\begin{itemize}
    \item We investigate a new A11y-tree-based approach to accurate and efficient on-device mobile intent extraction without relying on screenshot-based visual inference.
    
    \item We propose AIX, a lightweight two-stage framework that combines semantic region-enhanced action representation to construct context-rich structured actions with fact-aware intent abstraction learning to preserve task-critical facts during intent inference with lightweight language models.
    
    \item We introduce MobileIntent-16K, a benchmark dataset comprising 16,388 mobile interaction trajectories across 81 scenarios and 205 apps, with temporally aligned A11y trees, screenshots, and videos.

    \item Comprehensive experiments demonstrate the
    effectiveness and efficiency of AIX. The trained MiMo-V2-3B model achieves 99\% of screenshot-based GPT-5's Bi-Fact F1 while using only 2.7\% of its input tokens.
\end{itemize}

\section{Related Work}
\subsection{Mobile User Intent Extraction}
Mobile user intent extraction from UI trajectories was first formulated by Berkovitch et al.~\cite{berkovitch2025identifying},
who infer users' goals from screenshot sequences annotated with user interactions. Building on this formulation, subsequent studies explore different ways to model visual interaction trajectories. Cohen et al.~\cite{cohen2025small} decompose intent inference by first interpreting individual interactions and then aggregating them into a trajectory-level intent. UI-JEPA~\cite{fu2025ui} learns predictive representations from screen videos to capture the temporal evolution of user behavior, while FC-MIR~\cite{yang2025fc} compresses visual trajectories to reduce frame redundancy before performing multimodal intent reasoning. Despite improving trajectory modeling from different perspectives, these methods rely on pixel-level visual observations, making resource-efficient on-device inference challenging.

Another line of work infers user intent from semantic action sequences. Ahmed et al.~\cite{ahmed2024leveraging} derive subgoals from observed actions and application context for intention recognition and next-action prediction. SummAct~\cite{zhang2025summact} similarly generates subgoals before summarizing the action sequence into an overall user intent. However, these methods assume that semantic action
descriptions are already available, leaving their derivation from raw mobile interaction trajectories unexplored.

In contrast, AIX derives context-rich structured semantic actions directly from A11y trees and then employs a lightweight language model to infer trajectory-level intent. This provides an efficient alternative to screenshot-based visual inference for on-device intent extraction.

\subsection{Structured UI Trees for Mobile UI Understanding}
Structured UI trees, such as Android view hierarchies and A11y trees, are often transformed into model-readable textual representations, such
as HTML-like representations and GUI descriptions. Wang et al.~\cite{wang2023enabling} convert Android view hierarchies into HTML-like representations for LLM-based conversational interaction with mobile UIs. Subsequent studies leverage similar structured signals for mobile task automation: DroidBot-GPT~\cite{wen2023droidbot} translates GUI states and available actions into natural-language prompts, AutoDroid~\cite{wen2024autodroid} prompts LLMs with HTML-style GUI representations, and MobileGPT~\cite{lee2024mobilegpt} preserves hierarchical UI information from Android layout files for memory-augmented task execution. AutoDroid-V2~\cite{wen2025autodroid} organizes UI structures and exploration histories into app documentation for code-based automation. A11y-Compressor~\cite{takeshita2026a11y} compresses linearized A11y trees to reduce observation redundancy in general GUI-agent environments. DailyDroid~\cite{zhang2026llms} further shows that text-only UI observations can achieve performance comparable to screenshot-based approaches in mobile task automation.

In contrast to these studies on mobile UI interaction and task automation, we investigate A11y trees for efficient user intent extraction from mobile UI interaction trajectories.

\begin{figure*}[t]
  \centering
  \includegraphics[width=0.9\textwidth]{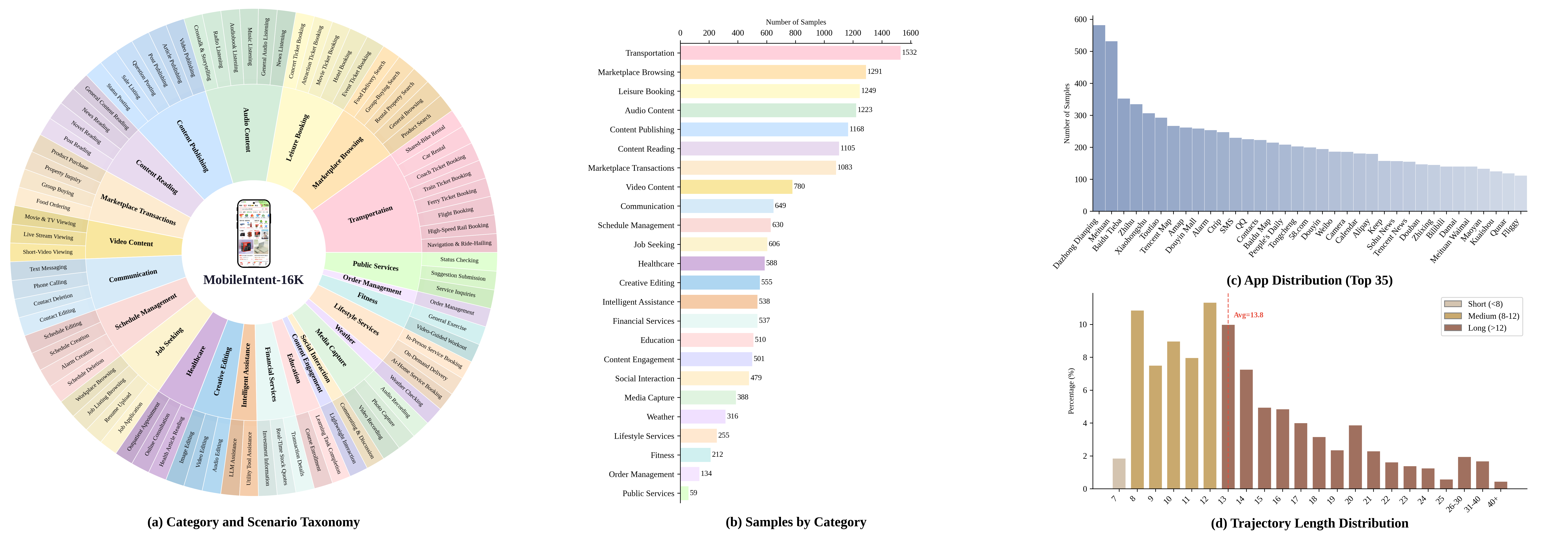}
  \caption{Statistics of MobileIntent-16K, including
(a) the category and scenario taxonomy,
(b) the trajectory counts by high-level categories,
(c) the distribution of trajectories in the top 35 apps by trajectory count, and (d) the distribution of trajectory lengths.}
\label{fig:dataset-distribution}
\end{figure*}

\section{The MobileIntent-16K Benchmark}
\label{sec:mobileintent-benchmark}
Existing mobile intent extraction studies commonly reuse GUI datasets originally collected for task execution, such as MoTIF~\cite{burns2021mobile}, AITW~\cite{rawles2023androidinthewild}, and AndroidControl~\cite{li2024effects}. However, when these datasets are repurposed for intent extraction, their original task instructions are typically used directly as trajectory-level intent labels, rather than intent descriptions specifically annotated from the observed interactions. Moreover, as shown in Table~\ref{tab:dataset-comparison}, existing GUI trajectory datasets typically contain relatively short interaction trajectories and provide incomplete coverage of interaction modalities, hindering systematic comparisons across different trajectory representations.

To address these limitations, we construct MobileIntent-16K, a benchmark dataset specifically designed for user intent extraction from mobile UI trajectories. It contains 16,388 trajectories collected across phones and tablets, covering 24 high-level categories, 81 fine-grained
scenarios, and 205 apps. As summarized in Figure~\ref{fig:dataset-distribution}, MobileIntent-16K provides broad activity and application coverage, while its trajectories contain 13.8 interaction steps on average, reflecting their long-horizon nature. Each trajectory includes a trajectory-level intent annotation together with temporally aligned screenshots, A11y trees, screen videos, and low-level user operations, establishing a comprehensive multimodal benchmark for mobile user intent extraction.

\noindent\textbf{Data Collection.}
We developed a customized collection platform that records temporally aligned screenshots, A11y trees, screen videos, and low-level user
operations during mobile interaction. The A11y trees were captured in XML format using Android UIAutomator through ADB. A total of 136 trained annotators completed tasks specified by scenario-level templates and, after completing each task, described the intent reflected
in their actual interaction trajectory. The templates were visible during task execution but specified only high-level user goals without prescribing particular apps, entities, or execution paths. Annotators were instructed to describe the goal actually completed in the recorded trajectory rather than directly reproduce the template. Occasional interaction errors were retained when annotators successfully recovered from them and completed the intended tasks, preserving natural variations in mobile interaction.

\begin{table}[t]
\small
\setlength{\tabcolsep}{2.2pt}
\centering
\begin{tabular}{ccccc}
\toprule
Datasets & Avg. Steps & Shot & A11y & Video \\
\midrule
MoTIF~\cite{burns2021mobile}
& 4.5 & \ding{52} & \ding{52} & \ding{56} \\
AITW~\cite{rawles2023androidinthewild}
& 6.5 & \ding{52} & \ding{56} & \ding{56} \\
AndroidControl~\cite{li2024effects}
& 5.5 & \ding{52} & \ding{52} & \ding{56} \\
IIW~\cite{fu2025ui}
& -- & \ding{56} & \ding{56} & \ding{52} \\
FingerTip-20K~\cite{yang2025fingertip}
& 11.1 & \ding{52} & \ding{52} & \ding{56} \\
\textbf{MobileIntent-16K (Ours)}
& \textbf{13.8} & \ding{52} & \ding{52} & \ding{52} \\
\bottomrule
\end{tabular}
\caption{Comparison of datasets for user intent extraction.}
\label{tab:dataset-comparison}
\end{table}

\noindent\textbf{Quality Control and Privacy.}
We apply a three-stage quality-control process consisting of rule-based completeness filtering, GPT-5-assisted consistency verification, and
manual inspection. We first remove trajectories with missing observations or interaction records. GPT-5~\cite{singh2025openai} then checks the consistency between recorded operations and the corresponding UI observations. Finally, 26 reviewers manually verify operation consistency, temporal alignment across modalities, and successful completion of the annotated intent. Minor annotation errors are corrected, whereas invalid trajectories are removed. We further exclude trajectories containing sensitive personal information and anonymize any remaining identifiers in screenshots, videos, and A11y trees before release. 

\noindent\textbf{Data Split.}
To evaluate cross-app generalization within each scenario, we construct a scenario-stratified split of MobileIntent-16K based on apps.
Within each fine-grained scenario, apps are randomly divided into training and test subsets using an approximate 3:1 ratio, and all
trajectories associated with the selected test apps in that scenario are assigned to the test set. This strategy preserves the
coverage of all fine-grained scenarios while preventing app overlap between the training and test sets within each scenario. The
resulting split contains 12,236 training trajectories and 4,152 test trajectories. Further details on the dataset construction process are provided in Appendix~A.

\begin{figure*}[t]
  \centering
  \includegraphics[width=0.95\textwidth]{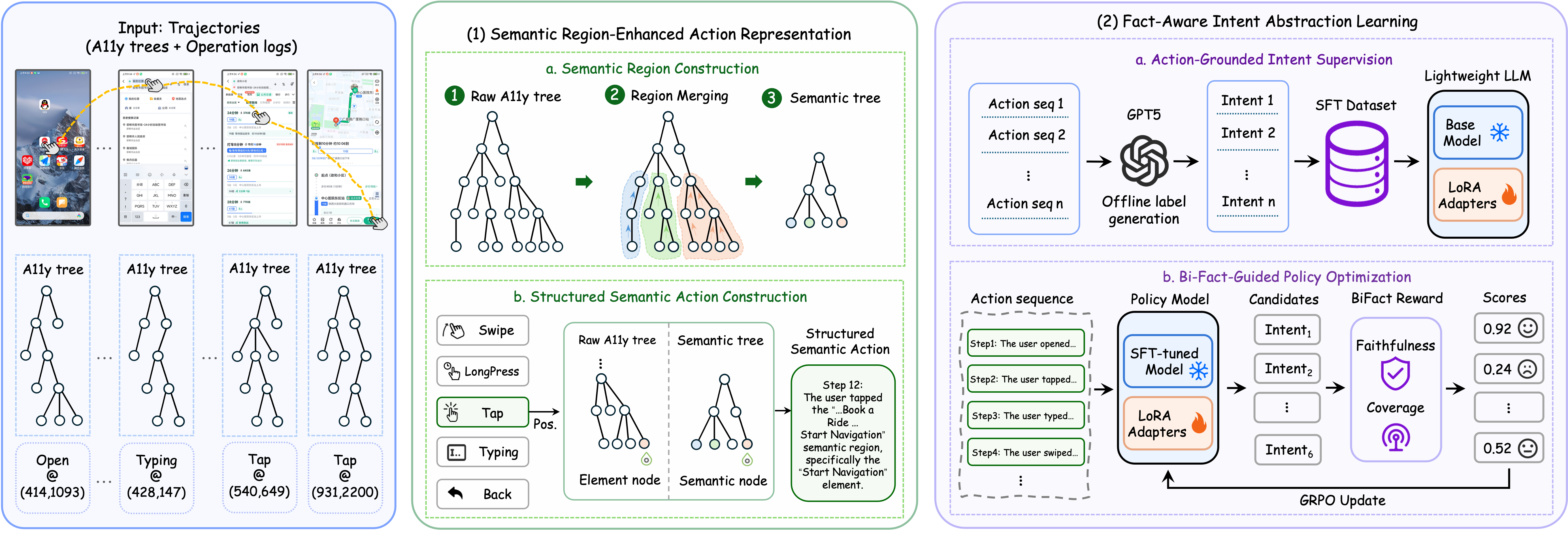}
  \caption{\textbf{Overview of AIX.}
  Given a trajectory of A11y trees and low-level user operations, AIX consists
  of two stages. (1) \emph{Semantic Region-Enhanced Action Representation}
  first constructs semantic trees by merging contextually related A11y nodes
  into semantic regions (1a), and then leverages the original A11y trees and
  the constructed semantic trees in an operation-specific manner to transform
  low-level user operations into structured semantic actions (1b).
  (2) \emph{Fact-Aware Intent Abstraction Learning} trains a lightweight
  language model to map the resulting action sequence to a high-level intent
  through action-grounded intent supervision (2a) and Bi-Fact-guided policy
  optimization (2b), while preserving task-critical facts.}
  \label{fig:aix-framework}
\end{figure*}

\section{The AIX Framework}
\label{sec:aix-framework}
\subsection{Problem Formulation}
We study user intent extraction from mobile UI interaction trajectories. A trajectory containing \(N\) interaction steps is denoted as
\[\mathcal{T}=\{(o_i,u_i)\}_{i=1}^{N},\] where \(o_i\) represents the UI observation associated with the \(i\)-th step, and \(u_i=(t_i,p_i)\) denotes the corresponding low-level user operation, where \(t_i\) is the operation type (e.g., \textit{Tap}, \textit{LongPress} or \textit{Typing}) and \(p_i\) records the associated operation position. Given the complete trajectory, the goal of the intent extraction task is to generate the high-level intent \(y\) as a concise natural-language description supported by the observed interactions:
\[f:\mathcal{T}\rightarrow y.\]

The observation \(o_i\) may be represented as a screenshot \(S_i\) or an A11y tree \(X_i\). AIX considers the latter setting, i.e., \(o_i=X_i\), and infers the trajectory-level intent from the A11y tree sequence and its associated low-level user operations.

\subsection{Overview}
As illustrated in Figure~\ref{fig:aix-framework}, AIX consists of two stages. Given a trajectory of A11y trees and associated low-level user operations, AIX first employs semantic region-enhanced action representation, which leverages semantic regions constructed from the A11y trees to transform low-level user operations into context-rich structured semantic actions. AIX then employs fact-aware intent abstraction learning to train a lightweight language model to map the resulting action sequence to a high-level user intent while preserving task-critical facts. This learning process combines action-grounded supervised fine-tuning with Bi-Fact-guided policy optimization.

\subsection{Semantic Region-Enhanced Action Representation}
\label{sec:semantic-action-representation}
The first stage of AIX transforms low-level user operations into a structured semantic action sequence by leveraging their corresponding A11y trees. A natural approach is to associate each user operation with the UI element in the corresponding A11y tree that contains its recorded position. Although this element-level representation precisely identifies the immediate operation target, it may omit the surrounding context required to interpret the interaction. As illustrated in Figure~\ref{fig:semantic-region-motivation}, the tapped element ``¥3227'' specifies only a price, whereas its surrounding region reveals the associated product, promotion, and purchase information.

As further illustrated in Figure~\ref{fig:semantic-region-motivation}, contextually related UI elements often form a connected local subtree that collectively describes a coherent interaction context. We refer to such a subtree as a semantic region. AIX consolidates such local subtrees into semantic nodes, each representing a semantic region, thereby constructing a semantic tree that preserves both regional context and hierarchical structure. It then applies operation-specific strategies to leverage the corresponding tree representations and transform each low-level user operation into a structured semantic action. Together, the structured semantic actions derived along the trajectory form a semantic action sequence.

\begin{algorithm}[t]
\caption{Semantic Region Construction}
\label{alg:semantic-region-construction}
\begin{algorithmic}[1]
\REQUIRE A11y tree \(X\)

\STATE \(\widetilde{X}\leftarrow\textsc{Copy}(X)\)
\FOR{each internal node \(v\) of \(\widetilde{X}\) in post-order}
    \STATE \(v\leftarrow\textsc{MergeSingleChild}(v)\)
    \STATE \(\mathcal{C}_v\leftarrow\mathrm{Children}(v)\)
    \IF{\(\mathcal{C}_v=\emptyset\)}
        \STATE \textbf{continue}
    \ENDIF

    \STATE \(m\leftarrow
    \textsc{EvaluateMergeCriterion}(v,\mathcal{C}_v)\)

    \IF{\(m=\textbf{Stop}\ \land\
    \textsc{AllLeaves}(\mathcal{C}_v)\)}
        \STATE \(m\leftarrow
        \textsc{RecoverMerge}(\mathcal{C}_v)\)
    \ENDIF

    \IF{\(m=\textbf{Merge}\ \land\
    |\mathcal{C}_v|>1\ \land\
    \textsc{AllLeaves}(\mathcal{C}_v)\)}
        \STATE \(v\leftarrow
        \textsc{MergeLeaves}(v,\mathcal{C}_v)\)
    \ENDIF
\ENDFOR
\RETURN \(\widetilde{X}\)
\end{algorithmic}
\end{algorithm}

\subsubsection{Semantic Region Construction}
\label{sec:semantic-region-construction}
However, identifying appropriate semantic regions is non-trivial because A11y trees do not explicitly annotate their semantic boundaries. A UI element may belong to multiple nested subtrees, ranging from a fine-grained UI control to a screen-level layout. Thus, selecting an ancestor at a fixed tree depth is unreliable: an overly shallow region may provide little additional context beyond the operated element, whereas an overly deep region may incorporate irrelevant information from other UI components.

To address this challenge, AIX employs the bottom-up, structure-guided heuristic algorithm detailed in Algorithm~\ref{alg:semantic-region-construction} to construct a semantic tree \(\widetilde{X}_i\) from the A11y tree \(X_i\) at interaction step \(i\). Starting from a copy of \(X_i\), the algorithm processes internal nodes in post-order and progressively consolidates contextually related local subtrees into semantic nodes while preserving their hierarchical relationships.

Specifically, the algorithm comprises three complementary stages: structural simplification, boundary evaluation, and merge recovery.
For each internal node \(v\) visited in post-order, the algorithm first collapses redundant single-child layout chains using
\textsc{MergeSingleChild}. Such chains often reflect semantically redundant layers introduced by nested Android containers. It then invokes \textsc{EvaluateMergeCriterion} to determine whether the children of \(v\) form separate components or a coherent local context based on their structure configuration, informative attributes, and spatial bounds, thereby preventing unrelated components from being merged. During merge recovery, when the primary criterion returns
\textsc{Stop} and all children of \(v\) are leaves,
\textsc{RecoverMerge} re-examines their local structural consistency.
If merging is supported, \textsc{MergeLeaves} spatially orders and deduplicates
the \texttt{text} and \texttt{content-desc} attributes of the leaf children,
storing the aggregated content in the \texttt{text} attribute of \(v\). The node \(v\) retains its original spatial bounds and represents the
consolidated semantic region. After all internal nodes have been
processed, the remaining and consolidated nodes constitute the
semantic tree \(\widetilde{X}_i\). Further implementation details are provided in Appendix~B and supplementary code.

\subsubsection{Structured Semantic Action Construction} 
\label{sec:semantic-action-construction}
Since different operation types serve distinct interaction purposes, AIX leverages the contextual information provided by semantic trees in an operation-specific manner to construct a structured semantic action \(\hat{a}_i\) for each operation \(u_i=(t_i,p_i)\).

\textit{Tap} and \textit{LongPress} operations are commonly used to
select, activate, or manipulate existing UI components. To capture both the immediate target and the context specifying its role, AIX represents each such operation by combining the operated element with its corresponding semantic region:
\[
e_i=\mathcal{G}_{\mathrm{elem}}(p_i,X_i),
\qquad
r_i=\mathcal{G}_{\mathrm{region}}(p_i,\widetilde{X}_i),
\]
where, given the operation position \(p_i\),
\(\mathcal{G}_{\mathrm{elem}}\) locates the element node \(e_i\)
in the A11y tree \(X_i\), while \(\mathcal{G}_{\mathrm{region}}\) locates
its corresponding semantic node \(r_i\) in the semantic tree
\(\widetilde{X}_i\).  AIX then extracts their textual content to construct a structured
semantic action comprising the operation type, the surrounding semantic
region, and the operated element. If the located element contains meaningful
text, it is used directly. Otherwise, AIX searches upward for at most three levels, using
the nearest informative text from its siblings or ancestors to supplement
text-empty targets such as unlabeled icons.

A \textit{Typing} operation typically enters new textual content into an
input field. AIX therefore recovers the entered content by comparing the
corresponding semantic regions before and after the input is committed:
\[
r_i^{-}=\mathcal{G}_{\mathrm{region}}
(p_i,\widetilde{X}_i^{-}),
\qquad
r_i^{+}=\mathcal{G}_{\mathrm{region}}
(p_i,\widetilde{X}_i^{+}),
\]
where \(\widetilde{X}_i^{-}\) and \(\widetilde{X}_i^{+}\) denote the
semantic trees at the typing step and the first subsequent interaction
step, respectively, while \(r_i^{-}\) and \(r_i^{+}\) are the corresponding
semantic nodes located using the operation position \(p_i\) recorded at
the typing step. AIX compares the textual content of the two semantic nodes using
Longest Common Subsequence (LCS)~\cite{hirschberg1977algorithms}.
The shared text is treated as unchanged context, while the newly introduced
text in \(r_i^{+}\) is recovered as the entered content \(c_i\). The
operation type and recovered content are then organized into the structured
semantic action \(\hat{a}_i\).

Other operations, such as \textit{Back}, \textit{Swipe}, and \textit{Wait},
are constructed as structured semantic actions using operation-specific
templates. Applying the above construction strategies to all interaction steps produces the N-step structured semantic action sequence:
\[
\widehat{\mathcal{A}}
=
(\hat{a}_1,\hat{a}_2,\ldots,\hat{a}_N).
\]

\subsection{Fact-Aware Intent Abstraction Learning} \label{sec:intent-abstraction-learning}
Given the structured action sequence
\(\widehat{\mathcal{A}}\), AIX employs a lightweight language model to
generate a concise trajectory-level intent while preserving task-critical facts, such as navigation destinations, travel dates and movie titles.

\subsubsection{Action-Grounded Intent Supervision} 
\label{sec:action-grounded-supervision} 
Off-the-shelf lightweight language models have limited ability to reliably abstract action sequences into high-level intents. We therefore improve their intent abstraction capability through supervised fine-tuning (SFT). However, directly using human-annotated intents as supervision may introduce an input--target mismatch. This mismatch arises not from the annotations, which faithfully describe the original trajectories, but from task-critical facts that may be lost during structured semantic action extraction. Training the model to reproduce facts absent from its input could therefore encourage unsupported generation.

To address this problem, we observe that frontier models (e.g., GPT-5) exhibit strong intent abstraction capability from action
sequences, as shown in Table~\ref{tab:input-modality-comparison}. We therefore use GPT-5 as an offline teacher to generate an action-grounded intent target solely from each structured semantic action sequence:
\[
y_j^{\mathrm{T}}
=
g_{\mathrm{T}}(\widehat{\mathcal{A}}_j),
\]
where \(j\) indexes the training samples and \(y_j^{\mathrm{T}}\) denotes the
teacher-generated intent target. The lightweight model is then fine-tuned on
the resulting \((\widehat{\mathcal{A}}_j,y_j^{\mathrm{T}})\) pairs, enabling
it to learn effective intent abstraction from structured action sequences.

\begin{table}[t]
\centering
\small
\renewcommand{\arraystretch}{1.12}
\begin{tabular*}{\columnwidth}{
@{\extracolsep{\fill}}lccccc@{}}
\toprule
\multirow[c]{2}{*}[-0.6ex]{Model}
& \multirow[c]{2}{*}[-0.6ex]{Input}
& \multirow[c]{2}{*}[-0.6ex]{\shortstack[c]{Cosine\\Score}}
& \multicolumn{3}{c}{Micro Bi-Fact} \\
\cmidrule(lr){4-6}
& & & P & R & F1 \\
\midrule
\multirow[c]{2}{*}{GPT-5}
& Shot
& \textbf{0.7402}
& 0.9269
& \textbf{0.7339}
& \textbf{0.8192} \\
& A11y
& 0.7392
& \textbf{0.9393}
& 0.7051
& 0.8055 \\
\cmidrule(lr){1-6}

\multirow[c]{2}{*}{Gemini-2.5-Pro}
& Shot
& 0.7555
& 0.9049
& 0.6686
& 0.7690 \\
& A11y
& \textbf{0.7827}
& \textbf{0.9311}
& \textbf{0.7035}
& \textbf{0.8015} \\
\cmidrule(lr){1-6}

\multirow[c]{2}{*}{Qwen3.5-Plus}
& Shot
& \textbf{0.7529}
& 0.9166
& \textbf{0.7007}
& 0.7942 \\
& A11y
& 0.7454
& \textbf{0.9283}
& 0.6942
& \textbf{0.7943} \\
\cmidrule(lr){1-6}

\multirow[c]{2}{*}{MiMo-V2-Omni}
& Shot
& 0.7588
& 0.9056
& \textbf{0.7027}
& 0.7913 \\
& A11y
& \textbf{0.7613}
& \textbf{0.9217}
& 0.6937
& \textbf{0.7916} \\
\bottomrule
\end{tabular*}

\caption{Comparison of screenshot-based and A11y tree-based intent
extraction on the full MobileIntent-16K dataset.}
\label{tab:input-modality-comparison}
\end{table}

\subsubsection{Bi-Fact-Guided Policy Optimization} 
\label{sec:bifact-policy-optimization} 
Although SFT equips the lightweight model with basic intent abstraction capability, its token-level cross-entropy objective does not explicitly prioritize task-critical facts, potentially leading to factual omissions. To address this limitation, AIX further optimizes the SFT model using Group Relative Policy Optimization (GRPO)~\cite{shao2024deepseekmath} with a Bi-Fact reward.

Given a candidate intent \(y\) and a reference fact set
\(\mathcal{F}^{*}\), the sample-level Bi-Fact reward is defined as the
harmonic mean of fact precision \(P_{\mathrm{fact}}\) and fact recall
\(R_{\mathrm{fact}}\):
\[
R_{\mathrm{BiFact}}(y,\mathcal{F}^{*})
=
\frac{2P_{\mathrm{fact}}R_{\mathrm{fact}}}
{P_{\mathrm{fact}}+R_{\mathrm{fact}}}.
\]

Effective optimization requires an informative and reliable reference fact set. We enrich the facts extracted from human-annotated intents with intent facts inferred by GPT-5 from screenshot trajectories. Specifically, we select 3,010 training samples for which the GPT-5-generated intents fully cover the facts extracted from the corresponding human-annotated intents (\(R_{\mathrm{fact}}=1\)). For each retained sample, facts extracted from the human-annotated intent and the GPT-5-generated intent are first merged and then manually verified against the corresponding structured semantic action sequence. Unsupported facts are removed, and the verified facts are semantically deduplicated to form the final reference fact set.

As illustrated in Figure~\ref{fig:aix-framework}(2b), for each structured
semantic action sequence, the policy model samples a group of candidate
intents, each of which is assigned an \(R_{\mathrm{BiFact}}\) reward
computed using GPT-OSS-120B~\cite{agarwal2025gpt}. GRPO then updates the policy model based on
the relative rewards within the group, thereby promoting critical-fact
coverage while discouraging unsupported generation.

\begin{table}[t]
\centering
\small
\renewcommand{\arraystretch}{1.12}
\begin{tabular*}{\columnwidth}{
@{\extracolsep{\fill}}
lcccc
@{}
}
\toprule
\multicolumn{1}{c}{
  \multirow[c]{2}{*}[-0.5ex]{Action Representation}
}
&
\multicolumn{1}{c}{
  \multirow[c]{2}{*}[-0.5ex]{\shortstack[c]{Cosine\\Score}}
}
&
\multicolumn{3}{c}{Micro Bi-Fact}
\\
\cmidrule(lr){3-5}
&& P & R & F1\\
\midrule
Element-only & 0.7511 & 0.8673 & 0.5022 & 0.6361\\
Region-only & 0.7554 & 0.8753 & 0.5484 & 0.6743\\
\textbf{Region-Enhanced (Ours)}
& \textbf{0.7632}
& \textbf{0.9024}
& \textbf{0.6061}
& \textbf{0.7252}\\
\bottomrule
\end{tabular*}
\caption{Ablation study of A11y tree-based action representations on
the MobileIntent-16K test set.}
\label{tab:action-representation-ablation}
\end{table}

\section{Experiments}
\label{sec:experiments}
We conduct experiments to evaluate whether A11y trees provide an effective and lightweight alternative to screenshots for intent extraction, and to assess the overall performance and efficiency of the proposed AIX framework.

\subsection{Evaluation Metrics}
\label{sec:evaluation-metrics}
Across all experiments, we use the human-annotated intents as the ground-truth references for evaluation. We adopt Micro Bi-Fact F1~\cite{caduri2025bi} as the primary evaluation metric because it measures factual precision and coverage in
generated intents. Each human-annotated intent and model prediction is decomposed into atomic facts and matched through bidirectional entailment. Micro Bi-Fact aggregates true-positive, false-positive, and false-negative fact counts across the corresponding evaluation set before computing precision, recall, and F1. Reference facts are extracted once from the human-annotated intents, and the same GPT-5-based
evaluation procedure is applied to all methods.

We additionally report cosine similarity computed using paraphrase-multilingual-MiniLM-L12-v2~\cite{reimers2019sentence}
as a complementary measure of semantic similarity. Further evaluation details and a discussion of conventional text-similarity metrics are
provided in Appendix~C.

\subsection{A11y trees vs. Screenshots}
\label{sec:input-modality-comparison}
We evaluate GPT-5~\cite{singh2025openai}, Gemini-2.5-Pro~\cite{comanici2025gemini}, Qwen3.5-Plus~\cite{qwen3.5}, and MiMo-V2-Omni~\cite{xiao2026mimo} on the full MobileIntent-16K dataset under two trajectory modalities. In the screenshot setting, each operation position is visually marked on the corresponding screenshot~\cite{yang2023set}, and the model derives a step-level action from the marked
screenshot and operation type. In the A11y setting, step-level semantic actions are constructed from A11y trees and low-level operations using the proposed semantic region-enhanced action representation. Under both settings, the same model infers the trajectory-level intent from the resulting action sequence.

As shown in Table~\ref{tab:input-modality-comparison}, GPT-5 with screenshots achieves the highest Micro Bi-Fact F1 of 0.8192, while its A11y-based
counterpart achieves a comparable 0.8055, with nearly identical cosine similarity (0.7402 vs.\ 0.7392). The A11y-based setting also yields comparable or higher Micro Bi-Fact F1 for the other three models. These findings indicate that A11y trees retain sufficient factual and semantic information to provide an effective alternative to screenshot-based inference.

\subsection{Effectiveness and Efficiency of AIX}
\noindent\textbf{Effect of Semantic Region Enhancement.}
\label{sec:aix-effectiveness-efficiency}
We compare three A11y tree-based action representations:
\textit{Element-only}, a naive baseline that constructs actions using only
the operated UI elements; \textit{Region-only}, which replaces operated
elements with their corresponding semantic regions; and
\textit{Region-Enhanced}, our proposed representation that incorporates
region-level semantics in an operation-specific manner, such as combining
the precise operated element with its semantic region for \textit{Tap} and
\textit{LongPress}. All representations are evaluated on the MobileIntent-16K test
set using MiMo-V2-3B without further training.

As shown in Table~\ref{tab:action-representation-ablation}, replacing isolated elements with
semantic regions improves Bi-Fact F1 from 0.6361 to 0.6743, demonstrating
the benefit of region-level context. The proposed semantic
region-enhanced action representation further improves F1 to 0.7252 and cosine similarity to 0.7632. These results show that semantic regions provide complementary context and that incorporating it in an operation-specific manner produces
context-rich structured actions.

\begin{table}[t]
\centering
\small
\renewcommand{\arraystretch}{1.12}
\begin{tabular*}{\columnwidth}{
@{\extracolsep{\fill}}
lcccc
@{}
}
\toprule
\multirow{2}{*}[-0.6ex]{Model}&
\multirow[c]{2}{*}[-0.6ex]{\shortstack[c]{Cosine\\Score}}&
\multicolumn{3}{c}{Micro Bi-Fact}\\
\cmidrule(lr){3-5}&& P & R & F1\\
\midrule
Qwen3-0.6B
& 0.5736 & 0.8054 & 0.2599 & 0.3930\\
\hspace{1em}\textit{+ AG-SFT}
& 0.7321 & 0.9205 & 0.6397 & 0.7549\\
\addlinespace[2pt]
Qwen3-1.7B
& 0.7154 & 0.8833 & 0.5021 & 0.6403\\
\hspace{1em}\textit{+ AG-SFT}
& 0.7324 & 0.9245 & 0.6713 & 0.7778\\
\addlinespace[2pt]
Qwen3-VL-2B
& \underline{0.7428} & 0.8823 & 0.6009 & 0.7149\\
\hspace{1em}\textit{+ AG-SFT}
& 0.7425 & 0.9295 & 0.6814 & 0.7863\\
\addlinespace[2pt]
MiMo-V2-3B
& \textbf{0.7632} &0.9024 & 0.6061 & 0.7252\\
\hspace{1em}\textit{+ AG-SFT}
& 0.7414 & \underline{0.9345} & \underline{0.6879} & \underline{0.7924}\\
\addlinespace[2pt]
\midrule
GPT-5 (A11y)
& 0.7367 & \textbf{0.9433} &\textbf{0.7092} &\textbf{0.8097}\\
\bottomrule
\end{tabular*}
\caption{Intent abstraction performance of lightweight models before and after action-grounded supervised fine-tuning (AG-SFT) on the MobileIntent-16K test set.}
\label{tab:supervised-finetuning}
\end{table}

\noindent\textbf{Effect of Action-Grounded Intent Supervision.}
Action-grounded intent supervision is performed on the full training set. As shown in Table~\ref{tab:supervised-finetuning}, it consistently improves all lightweight models. Micro Bi-Fact F1 increases from 0.3930 to 0.7549
for Qwen3-0.6B, from 0.7149 to 0.7863 for Qwen3-VL-2B~\cite{bai2025qwen3}. After supervision,
MiMo-V2-3B reaches a Micro Bi-Fact F1 of 0.7924, approaching the GPT-5 teacher evaluated on the same test set under the
same structured-action input setting (0.8097). These results show that action-grounded supervision substantially improves
lightweight models' intent abstraction capability.

\noindent\textbf{Effect of Bi-Fact-Guided Policy Optimization.}
Using the selected training subset described in the
\textit{Bi-Fact-Guided Policy Optimization} section, Bi-Fact-guided policy optimization further improves the action-grounded fine-tuned models in Table~\ref{tab:supervised-finetuning}. Micro Bi-Fact F1 increases from 0.7778 to 0.8032 for Qwen3-1.7B and from 0.7924 to 0.8122 for MiMo-V2-3B, as reported in Table~\ref{tab:performance-efficiency}. The gains mainly arise from improved fact recall with stable precision, indicating that Bi-Fact optimization increases fact coverage without introducing substantial unsupported information.

\begin{table}[t]
\centering
\small
\setlength{\tabcolsep}{5pt}
\renewcommand{\arraystretch}{1.12}
\begin{tabular*}{\columnwidth}{
@{\extracolsep{\fill}}lcccc@{}}
\toprule
\multirow[c]{2}{*}[-0.6ex]{Model}
& \multirow[c]{2}{*}[-0.6ex]{\shortstack[c]{Avg. Input\\Tokens}}
& \multicolumn{3}{c}{Micro Bi-Fact} \\
\cmidrule(lr){3-5}
& & P & R & F1 \\
\midrule
Qwen3-1.7B (AIX)
& 667
& 0.9270 & 0.7086 & 0.8032 \\
MiMo-V2-3B (AIX)
& \textbf{663}
& \underline{0.9320} & \underline{0.7197} & \underline{0.8122} \\
\midrule
GPT-5 (A11y)
& 2,545
& \textbf{0.9433} & 0.7092 & 0.8097 \\
GPT-5 (shot)
& 24,404
& 0.9297 & \textbf{0.7344} & \textbf{0.8206} \\
\bottomrule
\end{tabular*}
\caption{Intent extraction performance and average input tokens per
trajectory on the MobileIntent-16K test set.}
\label{tab:performance-efficiency}
\end{table}

\noindent\textbf{Performance and Computational Efficiency.}
Table~\ref{tab:performance-efficiency} compares AIX using two lightweight backbones with GPT-5 under A11y tree and screenshot settings. Input-token counts denote the average input per trajectory, including system prompts, and are computed using each model's tokenizer. With the same GPT-5 model and intent-summarization prompt, the screenshot-based approach consumes 24,404 tokens due to repeated visual inference over screenshots. In contrast, GPT-5 uses our semantic region-enhanced actions constructed
directly from A11y trees, eliminating step-level visual inference and reducing the input to 2,545 tokens while achieving a comparable Micro Bi-Fact F1 of 0.8097. 

AIX with MiMo-V2-3B achieves a slightly higher Micro Bi-Fact F1 than A11y-base GPT-5 (0.8122) using only 663 input tokens per
trajectory. This token reduction benefits from task-specific fine-tuning, which enables intent extraction with concise instructions. Overall, AIX with MiMo-V2-3B retains 99\% of the Micro Bi-Fact F1 of screenshot-based GPT-5 while using only 2.7\% as many input tokens, demonstrating a favorable performance--efficiency trade-off.

We further deployed a 4-bit-quantized MiMo-V2-3B model entirely on a Xiaomi 17 smartphone powered by the SM8850 SoC. It achieved prefill and decoding throughputs of 2,495 and 31.6 tokens/s, respectively, demonstrating the practical feasibility of on-device intent extraction.

\section{Conclusion}
\label{sec:conclusion}
In this work, we present AIX, a lightweight two-stage framework for mobile intent extraction from A11y tree trajectories. AIX first constructs semantic region-enhanced action representations to transform low-level operations into context-rich structured semantic actions, and then employs fact-aware intent abstraction learning to map these action sequences to high-level user intents while preserving task-critical facts. We further introduce MobileIntent-16K, a benchmark dataset containing 16,388 mobile interaction trajectories across 205 app with aligned A11y trees, screenshots, and videos. Experiments show that AIX achieves intent extraction performance comparable to screenshot-based approaches. AIX with MiMo-V2-3B achieves 99\% of the Micro Bi-Fact F1 of screenshot-based GPT-5 while requiring only 2.7\% of its input tokens, highlighting the effectiveness of A11y trees for accurate and efficient on-device intent extraction.

\bibliography{aaai2027}

\end{document}